\documentclass{article}
\usepackage{microtype,graphicx,booktabs,balance}
\usepackage{amsmath,amssymb,mathtools}
\usepackage{tikz}
\usepackage{colortbl,multirow}
\usetikzlibrary{arrows.meta,calc,positioning,plotmarks}
\usepackage[hyperfootnotes=false]{hyperref}

\usepackage[preprint]{icml2027}
\usepackage{amsthm}
\newtheorem{proposition}{Proposition}
\definecolor{ink}{HTML}{18354B}
\definecolor{blue}{HTML}{2455A6}
\definecolor{teal}{HTML}{00776F}
\definecolor{rust}{HTML}{B74121}
\definecolor{muted}{HTML}{536676}
\definecolor{grid}{HTML}{D6E0E6}
\definecolor{ice}{HTML}{E7EFFB}
\definecolor{mint}{HTML}{DDF2ED}
\definecolor{sand}{HTML}{FCE9DE}
\newcommand{\spark}{Spark-Regroup}

\newcommand{\key}{\mathbf{k}}
\newcommand{\query}{\mathbf{q}}

\icmltitlerunning{From Adjacency to Similarity in Compressed Sparse Attention Indexers}
\begin{document}
\twocolumn[
\icmltitle{From Adjacency to Similarity:\texorpdfstring{\\[1pt]}{ }%
{\large\bfseries Mitigating Periodic Weak Spots in Compressed Sparse Attention Indexers}}
\icmlsetsymbol{equal}{*}
\icmlsetsymbol{corresponding}{\textdagger}
\begin{icmlauthorlist}
  \icmlauthor{Zecheng Tang}{nju,equal}
  \icmlauthor{Peijie Diao}{nju,equal}
  \icmlauthor{Jiaye Fu}{hkust,equal}
  \icmlauthor{Xinyao Rao}{nju}\ificmlshowauthors\\\fi
  \icmlauthor{Liuxuan Sun}{nju}
  \icmlauthor{Minjun Yu}{nju}
  \icmlauthor{Qiu Shen}{nju}
  \icmlauthor{Wei Li}{nju,corresponding}
\end{icmlauthorlist}
\icmlaffiliation{nju}{Nanjing University}
\icmlaffiliation{hkust}{The Hong Kong University of Science and Technology}
\icmlcorrespondingauthor{Wei Li}{lexli@nju.edu.cn}
\icmlkeywords{Sparse attention, long-context retrieval, fourfold index compression, noncontiguous grouping, periodic weak spots}
\vskip 0.3in
]
\printAffiliationsAndNotice{\icmlEqualContribution}
\begin{abstract}
Recent large language models (LLMs) use sparse attention for efficient long-context inference, with lightweight indexers selecting relevant keys for each query.
Compressing adjacent keys into a single index key further reduces indexing cost, but it might introduce periodic weak spots: model performance can vary systematically as critical information shifts within a chunk and degrade substantially near chunk ends.
We hypothesize that signal dilution accounts for this phenomenon and derive two-sided bounds relating within-group logit variance to signal dilution.
To mitigate periodic weak spots, we introduce \spark{}, which groups keys by query-aware similarity rather than positional adjacency.
\spark{} employs nested temporal and feature-space bisections to construct equal-sized groups within fully visible query--key rectangles, allowing groups to span original chunk boundaries.
We evaluate \spark{} against contiguous chunking using a training-free sparse-attention adaptation of Qwen3.6-35B-A3B.
In a needle-in-a-haystack evaluation at a context length of 256K tokens, the contiguous baseline yields a best-to-worst phase gap of 28.71 percentage points, compared with 0.78 for \spark{}.
Overall, our results show that grouping keys by query-aware similarity mitigates periodic weak spots in compressed sparse attention indexers.
\end{abstract}
\section{Introduction}
\label{sec:intro}
Sparse attention enables large language models (LLMs) to scale
to million-token contexts by limiting each query's attention
to a small subset of preceding tokens.
Lightweight indexers, such as the one in DeepSeek Sparse Attention (DSA)
\citep{ds32}, reduce the cost of main attention but still score
every preceding token, making the indexer itself a computational
bottleneck.
Compressed sparse attention reduces this indexing cost by
aggregating multiple keys into representative index keys before
sparse selection, reducing the number of scored entries
\citep{ds4,qsa,glm53flash,msa2}.
Despite these differences in aggregation, each index key
typically represents a chunk of consecutive tokens.
\citet{pws} introduce the notion of \emph{periodic weak spots}
through their study of Compressed Sparse Attention (CSA), showing
that model performance can vary systematically as critical
information shifts within a chunk and degrade substantially near
chunk ends.
Similar behavior appears in MSA2 and QSA even though sequence
compression is confined to the indexer in both architectures
\citep[Appendix~F]{msa2}.
Together, these observations raise the question of whether
consecutive tokens should share an index key.

When multiple keys are compressed into a single index key, a
shared index score must represent their individual attention
responses.
If these responses differ substantially, the shared score can
dilute the strongest response and reduce the likelihood that the
corresponding group is selected.
We hypothesize that causal attention makes this vulnerability
phase-dependent: later tokens in a chunk can influence fewer of
the keys with which they are compressed, making their strong
responses more likely to remain isolated.
The position of critical information within a chunk can
therefore affect how well its response survives compression.
This motivates grouping keys with similar attention responses
across queries, rather than relying solely on positional
adjacency.

To reduce this dilution, we introduce \textbf{\spark{}}, which
determines group membership by query-aware similarity rather than
positional adjacency.
Starting from average pooling as an illustrative example, we
establish two-sided bounds relating within-group logit variance
to the dilution of the strongest response.
This analysis motivates grouping keys with similar
attention-logit vectors across shared queries, rather than merely
similar raw features or positions.
\spark{} estimates query-aware similarity through a
query-second-moment transform and realizes it using two nested
bisections (Figure~\ref{fig:schedule}).
Temporal bisection decomposes the causal region into fully
visible query--key rectangles and exact local blocks, determining
which queries can share a partition.
Within each rectangle, balanced feature-space bisection
recursively partitions keys into equal-sized groups, determining
which keys share an index key.
The resulting groups may span original chunk boundaries while
preserving the original group size and compression operator.

We evaluate \spark{} against contiguous chunking on
Qwen3.6-35B-A3B under a controlled, training-free setup with
average pooling.
Across six needle-in-a-haystack (NIAH) settings, \spark{}
improves worst-phase accuracy over contiguous chunking.
With eight-token records at 256K, it reduces the best-to-worst
phase gap from 28.71 to 0.78 percentage points.
These results support query-aware grouping as an effective way to
mitigate periodic weak spots in compressed sparse attention
indexers.

Our contributions are threefold.
First, we formalize signal dilution in compressed indexers and
derive two-sided bounds in terms of within-group logit variance,
leading to a multi-query grouping objective.
Second, we introduce \spark{}, an equal-sized, query-aware
grouping method that operates across original chunk boundaries
under causal visibility through nested temporal and feature-space
bisections.
Third, we investigate periodic weak spots using four- and eight-token
records with different key--value offsets, analyze a potential
same-chunk retrieval shortcut, and measure inference time.
\section{Related Work}
\label{sec:related}

\paragraph{Compressed sparse attention and periodic weak spots.}
Compressed indexers reduce scoring costs by aggregating adjacent keys into representative index keys through mean pooling \citep{moba,qsa} or learned aggregation \citep{glm53flash,msa2,ds4}.
Other approaches mitigate pooling distortion by adapting segment boundaries \citep{scale} or refining block scores using spectral or dispersion information \citep{prism,unique}.
Despite these differences, positional adjacency remains central to group formation.
Periodic weak spots have been observed in both chunked KV caches \citep{pws} and compressed indexers \citep{msa2}.
Existing mitigations include leaving selected indexer layers uncompressed \citep{msa2} and introducing token-level reranking within selected blocks \citep{hisa}.
\spark{} instead changes which keys share an index key while preserving the group size, unweighted mean pooling, and single-stage retrieval.

\paragraph{Noncontiguous grouping for sparse attention.}
Several approaches cluster nonadjacent keys in raw or normalized feature space and retrieve original KV pairs through cluster centroids \citep{squeezed,clusterkv,semantic}, without explicitly accounting for query-sensitive directions.
Alternative strategies reorder KV pairs according to aggregate query importance \citep{pbsattn} or merge similar blocks into virtual pages while preserving their internal membership \citep{mappedattention}.
Particularly relevant is the balanced clustering experiment in MSA2 \citep{msa2}, where grouping keys into quartets within 16-token blocks substantially degrades multi-key retrieval on RULER-32K.
However, clustering remains confined to the original blocks, which also serve as the retrieval units.
\spark{} removes both restrictions by regrouping individual keys across block boundaries and allowing each quartet to compete independently in top-$K$ selection.

\paragraph{Query-aware partitioning under causal attention.}
The query distribution provides a natural metric for measuring key similarity through attention logits.
ClusterAttention \citep{clusterattention} shares our use of the uncentered query second moment and recursive partitioning but constructs a global partition for bidirectional attention.
SIEVE \citep{sieve} further emphasizes likely retrieval targets, whereas TesseraKV \citep{tesserakv} combines centered query covariance with dispersion-based score correction.
Our uncentered metric captures mean-logit differences while retaining the original mean-key scoring rule.
For equal-sized grouping, we adapt the balanced recursive bisection algorithm of Spark-Reblock from Spark-H3 \citep{spark}, originally developed for video attention.
To accommodate causal visibility, we adopt the recursive mask decomposition of HyperAttention \citep{hyperattention} and partition keys independently within each visible historical rectangle.

\section{Method}
\label{sec:method}
When multiple keys are compressed into a single index key, a shared index score serves as a surrogate for their individual attention responses.
This can dilute a strong response, especially when the responses within a group differ substantially.
Later tokens can influence fewer keys within the same chunk under causal attention.
We hypothesize that this makes their strong responses more susceptible to dilution.
\spark{} aims to reduce dilution by grouping keys with similar attention-logit vectors while preserving the group size and compression operator.
To formalize this grouping criterion, we use average pooling as an illustrative example and formulate an objective based on within-group logit variance.

\subsection{Which Keys Should Share an Index Key?}
\label{sec:fidelity}

\paragraph{A single-query example.}
Given a query $\query$, let $z_i=\query^\top\key_i$ denote the pre-softmax attention logit of key $\key_i$.
We absorb the standard scaling factor $1/\sqrt{d}$ into the query vectors, where $d$ is the head dimension.
Under average pooling, a group $G$ of $m$ keys shares an index key $\bar{\key}_G=\frac{1}{m}\sum_{i\in G}\key_i$, whose logit is the average of the individual logits, $\bar z_G=\frac{1}{m}\sum_{i\in G}z_i$.

Consider twelve consecutive keys partitioned into three contiguous chunks of four.
Their attention logits are shown below, with the pooled logit beneath each chunk.
\[
 \underbrace{(0,0,0,\mathbf{12})}_{3},\quad
 \underbrace{(7,7,7,7)}_{7},\quad
 \underbrace{(8,8,8,0)}_{6}.
\]
Although the first chunk contains the highest individual logit, $12$, the three zeros reduce its pooled logit to $3$.
With a budget of one entry, the indexer selects the middle chunk, excluding the highest-scoring key.
Regrouping the same keys by logit similarity while preserving the group size and compression operator yields
\[
 \underbrace{(\mathbf{12},8,8,8)}_{9},\quad
 \underbrace{(7,7,7,7)}_{7},\quad
 \underbrace{(0,0,0,0)}_{0}.
\]
The group containing the highest-scoring key now scores $9$, overtaking the middle group, whose score remains $7$.
Regrouping thus preserves more of the original signal by narrowing the logit differences within the group.

\paragraph{Signal dilution and logit dispersion.}
We now formalize the relationship between signal dilution and within-group logit differences.
Let $t\in\arg\max_{i\in G}z_i$.
We quantify \emph{signal dilution} by the drop from the highest individual logit to the pooled logit,
\begin{equation}
\label{eq:logit-drop}
 \Delta_{\query}(G)=z_t-\bar z_G
 =\frac{1}{m}\sum_{j\in G}(z_t-z_j).
\end{equation}
Since the same pooled logit represents every key in the group, we define the logit approximation error as the mean squared error between the individual logits and this shared value.
Under average pooling, this error equals the within-group logit variance,
\begin{equation}
\label{eq:dispersion}
 V_{\query}(G)=\frac{1}{m}\sum_{i\in G}(z_i-\bar z_G)^2.
\end{equation}
The following proposition establishes a two-sided relationship between within-group logit variance and signal dilution.

\begin{proposition}[Signal Dilution under Average Pooling]
\label{prop:dilution}
For any query $\query$ and any group $G$ of $m\geq 2$ keys, the logit drop under average pooling satisfies
\begin{equation}
\label{eq:dilution}
 \boxed{\sqrt{\frac{V_{\query}(G)}{m-1}}
 \leq\Delta_{\query}(G)
 \leq\sqrt{(m-1)V_{\query}(G)}.}
\end{equation}
\end{proposition}

Proposition~\ref{prop:dilution} establishes that any nonzero within-group logit variance necessarily induces signal dilution.

Appendix~\ref{app:theory} gives the proof.
Appendices~\ref{app:weighted-dilution} and~\ref{app:channel-dilution} derive upper bounds for token-wise weighted and channel-wise weighted pooling, respectively.

\paragraph{A multi-query grouping objective.}
In practice, a single partition must serve multiple queries, and different keys may attain the highest logit for different queries.
Let $\mathbf Q=[\query_1,\ldots,\query_S]^\top\in\mathbb R^{S\times d}$ denote the matrix of $S$ queries, and define the average within-group variance as
\[
 V_{\mathbf Q}(G)=\frac{1}{S}\sum_{s=1}^S V_{\query_s}(G).
\]
Squaring Eq.~\eqref{eq:dilution} and averaging over queries yields
\[
 \boxed{\frac{V_{\mathbf Q}(G)}{m-1}
 \leq\frac{1}{S}\sum_{s=1}^S\Delta_{\query_s}(G)^2
 \leq(m-1)V_{\mathbf Q}(G).}
\]
For a given group size $m$, the mean squared signal dilution is therefore equivalent to the average within-group logit variance up to constant factors.
This motivates minimizing the total within-group variance across all groups.

Given $N$ keys with $m\mid N$, let $\Pi_m(N)$ denote the set of all partitions into disjoint groups of size $m$.
We seek
\begin{equation}
\label{eq:objective}
 \boxed{\displaystyle
 \mathcal P^*\in\underset{\mathcal P\in\Pi_m(N)}{\arg\min}
 \sum_{G\in\mathcal P}V_{\mathbf Q}(G).}
\end{equation}

To express this objective in terms of key similarity, let $\mathbf z_i=\mathbf Q\key_i\in\mathbb R^S$ denote the \emph{attention-logit vector} of key $\key_i$ across the shared queries.
We define the squared \emph{query-aware distance} between two keys as the mean squared difference between their logit vectors,
\begin{equation}
\label{eq:dissimilarity}
\begin{aligned}
 d_{\mathbf Q}^2(\key_i,\key_j)
 &=\frac{1}{S}\|\mathbf z_i-\mathbf z_j\|_2^2\\
 &=(\key_i-\key_j)^\top\mathbf M(\key_i-\key_j),
\end{aligned}
\end{equation}
where $\mathbf M=\frac{1}{S}\mathbf Q^\top\mathbf Q$ is the uncentered second moment of the queries.
The within-group variance admits the following pairwise representation (Appendix~\ref{app:pairwise-objective}),
\begin{equation}
\label{eq:distortion}
 V_{\mathbf Q}(G)=\frac{1}{2m^2}\sum_{i,j\in G}
 d_{\mathbf Q}^2(\key_i,\key_j).
\end{equation}
This objective motivates an efficient partitioning scheme that groups keys by their attention-logit similarity across shared queries (Section~\ref{sec:regroup}).

\subsection{\spark{}: Recursive Grouping by Query-Aware Similarity}
\label{sec:regroup}

\begin{figure}[t]
\centering
\includegraphics[width=\columnwidth]{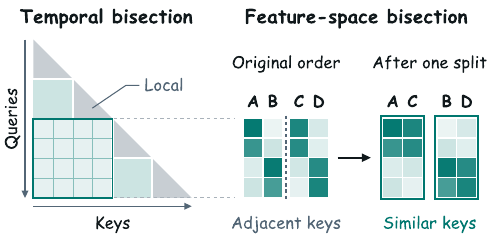}
\caption{\textbf{Two bisections in \spark{}.}
Queries in each rectangle share a key partition. Gray triangles retain exact local attention.
In the outlined $4\times4$ block, darker cells indicate higher logits.
One split pairs A with C and B with D based on logit similarity across queries.
We use $m=2$ only for illustration. All sparse configurations use $m=4$.}
\label{fig:schedule}
\end{figure}
Guided by Eq.~\eqref{eq:objective}, \spark{} constructs equal-sized groups using two nested bisections (Figure~\ref{fig:schedule}).
Temporal bisection divides the causal attention region into fully visible query--key rectangles and diagonal causal blocks.
Within each rectangle, feature-space bisection groups keys by query-aware similarity.

\paragraph{Query-aware features.}
Let $\mathcal Q$ and $\mathcal K$ be sets of query and key positions such that every query in $\mathcal Q$ can attend to every key in $\mathcal K$.
Within this rectangle $\mathcal Q\times\mathcal K$, we seek a shared partition $\mathcal G_{\mathcal Q}(\mathcal K)$ guided by Eq.~\eqref{eq:objective}.

Let $\mathbf Q$ denote the matrix of queries at positions in $\mathcal Q$, with $S=|\mathcal Q|$.
Computing each attention-logit vector $\mathbf Q\key_i$ would require scoring every key against every query.
By Eq.~\eqref{eq:dissimilarity}, however, the query-aware distance depends on $\mathbf Q$ only through its uncentered second moment $\mathbf M$.
We therefore factor $\mathbf M$ once per rectangle and transform each key into a query-aware feature,
\begin{equation}
\label{eq:transform}
 \mathbf M=\mathbf A\mathbf A^\top,\qquad
 \mathbf x_i=\mathbf A^\top\key_i.
\end{equation}
For any $i,j\in\mathcal K$, the query-aware distance then reduces to the Euclidean distance in the transformed space,
\begin{equation}
\label{eq:metric}
 d_{\mathbf Q}^2(\key_i,\key_j)=\|\mathbf x_i-\mathbf x_j\|_2^2.
\end{equation}
For an exact factorization of $\mathbf M$, cosine similarity between nonzero transformed features equals cosine similarity between their attention-logit vectors (Appendix~\ref{app:pairwise-objective}).
We use cosine similarity in the transformed space as a practical splitting criterion, preserving the alignment of attention-logit vectors while discarding their magnitude.
In practice, we estimate $\mathbf M$ from sampled queries and regularize it before factorization (Appendix~\ref{app:moment}).

\paragraph{Balanced feature-space bisection.}
Nearest-center assignment can yield unequal group sizes.
Following Spark-H3 \citep{spark}, we instead estimate two landmark-based centers $\mathbf c_L$ and $\mathbf c_R$ at each split (Appendix~\ref{app:landmarks}) and rank keys by their relative affinity to them:
\begin{equation}
\label{eq:split}
 f(i)=\cos(\mathbf x_i,\mathbf c_R)-\cos(\mathbf x_i,\mathbf c_L).
\end{equation}
We split $\mathcal K$ at the median of $f(i)$, assigning the lower half to $\mathcal K_L$ and the upper half to $\mathcal K_R$, breaking ties by key order within the parent set.
Assuming $|\mathcal K|/m$ is a power of two, we recursively apply this procedure until each group contains exactly $m$ keys.
To exploit GPU parallelism, we compute split scores for up to four consecutive levels of a landmark tree using a single batched GEMM.
We then apply rank cutoffs level by level (Appendix~\ref{app:landmarks}).
We denote the resulting partition by $\mathcal G_{\mathcal Q}(\mathcal K)$.
Each group can combine keys from different original chunks and is shared by all queries in $\mathcal Q$.

\paragraph{Temporal bisection for causal attention.}
\phantomsection
\label{sec:schedule}
Feature-space bisection determines \emph{which keys} share an index key.
Temporal bisection determines \emph{which queries} can share the resulting partition.
To reuse one partition across a rectangle $\mathcal Q\times\mathcal K$, every key in $\mathcal K$ must be visible to every query in $\mathcal Q$.

Let $i$ and $j$ index query and key positions, respectively.
For a contiguous interval $I$ of token positions, the causal attention region is $\mathcal A(I)=\{(i,j)\in I\times I:j\leq i\}$.
Bisecting $I$ into consecutive halves $I_L$ and $I_R$ yields two smaller causal regions, $\mathcal A(I_L)$ and $\mathcal A(I_R)$, together with a fully visible rectangle $I_R\times I_L$.
We apply feature-space bisection with $\mathcal Q=I_R$ and $\mathcal K=I_L$ to construct a shared partition $\mathcal G_{I_R}(I_L)$ in this rectangle, and recurse on the two causal regions.
Recursion terminates at leaf diagonal blocks of length $B$, within which we retain exact local causal attention.
Every query--key pair outside these leaf diagonal blocks belongs to exactly one fully visible rectangle.

For a query at position $i$, we collect the groups from all rectangles whose query interval contains $i$.
Together with the visible, uncompressed portion of the leaf diagonal block containing $i$, these groups cover every key visible at $i$ exactly once.

\paragraph{Complexity analysis.}
Feature-space bisection takes linear time at each of its $O(\log(n/m))$ levels for $n$ keys.
Summing this cost over the $O(\log(N/B))$ temporal levels yields the following bound, proved in Appendix~\ref{app:regrouping-cost}.

\begin{proposition}[Regrouping Complexity]
\label{prop:regrouping}
For a sequence of length $N$, \spark{} constructs all shared partitions on a single temporal tree in $O(N\log^2 N)$ time for fixed model dimensions and landmark budget, using linear-time median selection and partitioning.
\end{proposition}

\paragraph{Chunked prefilling.}
For full-sequence prefilling, Proposition~\ref{prop:regrouping} shows that regrouping itself takes $O(N\log^2 N)$ time, which is subquadratic in $N$.
In practice, however, inference engines often use chunked prefilling to bound memory usage, processing the sequence in segments of $P$ tokens.
Under this scheduling, partitions are constructed over segment-level and cross-segment rectangles rather than a single temporal tree spanning the full sequence.
For each new segment, we use its queries to regroup the keys of every earlier segment separately, initializing each procedure with the corresponding original key order.
For fixed $P$, the cross-segment component makes the total regrouping cost quadratic in $N$ (Appendix~\ref{app:seg-cost}), although the cost within each segment remains subquadratic.
During decoding, we freeze the final prefill layout, append new KV pairs in order, and repeat sparse selection at each step.

\subsection{Training-Free Adaptation of Dense Attention}
\label{sec:interface}

To compare contiguous chunking and \spark{}, we adopt the parameter-free routing mechanism of MoBA \citep{moba} as the indexer for the ten full-attention layers of Qwen3.6-35B-A3B \citep{qwen36}, leaving its linear-attention layers unchanged.
We keep the pretrained model frozen and apply both grouping strategies without further training.
The indexer reuses the original queries and keys after normalization and rotary position embedding (RoPE) \citep{rope}, requiring no additional projections.

\paragraph{Index construction.}
Under grouped-query attention (GQA), each KV head $g$ serves a set of query heads $\mathcal H_g$ \citep{gqa}.
Let $\query_{i,h}$ denote the query at position $i$ in head $h\in\mathcal H_g$ and $\key_{j,g}$ the key at position $j$ in KV head $g$.
For a query at position $i$, let $\mathcal P_{i,g}$ denote the partition of the indexed history into groups of $m$ positions for KV head $g$.
The contiguous baseline assigns every $m$ consecutive keys to one group.
For \spark{}, each KV head $g$ independently applies the partitioning scheme in Section~\ref{sec:regroup}, estimating its query second moment from the query heads in $\mathcal H_g$ (Appendix~\ref{app:moment}).
For each group $G\in\mathcal P_{i,g}$, we apply average pooling to the original keys $\key_{j,g}$ to obtain a shared index key,
\begin{equation}
\label{eq:entry}
 \bar{\key}_{G,g}=\frac{1}{m}\sum_{j\in G}\key_{j,g}.
\end{equation}
Transformed features determine group membership only.
Both grouping rules use the same group size and compression operator.

\paragraph{Top-$K$ sparse selection.}
Given an index score $s_{i,g}(G)$ for each candidate group $G\in\mathcal P_{i,g}$, the indexer selects at most $K$ entries per query position and KV head, or all entries if fewer are available.
Each query head applies a single softmax over the original KV pairs from the selected entries and the uncompressed local KV pairs.
The local region covers the unfinished chunk for contiguous chunking and the visible portion of the leaf diagonal block for \spark{}.

\paragraph{Sparse selection sharing.}
As in QSA \citep{qsa}, \emph{Global-shared} uses the same top-$K$ groups for all query heads.
On frozen Qwen3.6, we rank groups by $\sum_g s_{i,g}(G)$, which requires a common partition across KV heads.
We use this rule only with contiguous chunking.
\emph{GQA-shared}, used in all reported \spark{} runs, independently selects the top-$K$ groups from $\mathcal P_{i,g}$ for each KV head $g$.
All query heads in $\mathcal H_g$ share this selection.

\paragraph{Index score aggregation.}
We consider two rules for computing this score from the query-head logits.
\emph{ReLU--Sum}, used by QSA \citep{qsa,qwen4}, rectifies each query-head logit before summation:
\begin{equation}
\label{eq:group}
 s_{i,g}(G)=
 \sum_{h\in\mathcal H_g}
 \operatorname{ReLU}\!\left(
 \query_{i,h}^\top\bar{\key}_{G,g}\right).
\end{equation}
\emph{Sum} instead aggregates the query-head logits without a nonlinearity.
By linearity, we aggregate the query heads before computing the index score:
\begin{equation}
\label{eq:sum}
 s_{i,g}(G)=
 \left(\sum_{h\in\mathcal H_g}\query_{i,h}\right)^\top
 \bar{\key}_{G,g}.
\end{equation}
This reduces the number of index dot products by a factor of $|\mathcal H_g|$.
We use the mean query in practice, scaling all scores by $1/|\mathcal H_g|$ without changing their ranking in exact arithmetic.
\section{Experiments}
\label{sec:eval}
\def\accuracyFour{%
Qwen3.6 (dense) & --- & 0.20 & 98.05 & 98.19 & 0.98 & 97.07 & 97.51 & 0.98 & 89.06 & 89.55 \\
Qwen4 (QSA) & Contiguous & 10.55 & 87.70 & 94.29 & 19.14 & 77.34 & 88.28 & 31.64 & 60.55 & 78.66 \\
\midrule
\multicolumn{11}{@{}l}{\textit{Frozen Qwen3.6}}\\
Global / ReLU--Sum & Contiguous & 13.67 & 85.74 & 95.46 & 18.95 & 79.30 & 92.09 & 36.13 & 58.98 & 82.03 \\
\arrayrulecolor{black!38}\midrule[.32pt]\arrayrulecolor{black}
\multirow{2}{*}{GQA / ReLU--Sum} & Contiguous & 6.25 & 92.97 & 97.61 & 10.35 & 88.48 & 95.70 & 20.70 & 75.00 & 88.67 \\
 & \spark{} & \textcolor{teal}{\textbf{0.59}} & \textbf{98.24} & 98.54 & \textcolor{teal}{\textbf{0.98}} & \textbf{95.70} & 96.14 & \textcolor{teal}{\textbf{1.56}} & \textbf{87.70} & 88.38 \\
\arrayrulecolor{black!38}\midrule[.32pt]\arrayrulecolor{black}
\multirow{2}{*}{GQA / Sum} & Contiguous & 7.81 & 91.41 & 97.02 & 11.72 & 86.52 & 94.97 & 26.95 & 67.97 & 85.35 \\
 & \spark{} & \textcolor{teal}{\textbf{1.56}} & \textbf{97.46} & 98.49 & \textcolor{teal}{\textbf{0.59}} & \textbf{96.29} & 96.58 & \textcolor{teal}{\textbf{1.17}} & \textbf{85.74} & 86.33 \\
}
\def\accuracyEight{%
Qwen3.6 (dense) & --- & 0.00 & 100.00 & 100.00 & 0.39 & 98.63 & 98.88 & 0.78 & 97.66 & 98.14 \\
Qwen4 (QSA) & Contiguous & 1.17 & 98.63 & 99.27 & 8.40 & 91.02 & 96.09 & 21.68 & 67.58 & 81.01 \\
\midrule
\multicolumn{11}{@{}l}{\textit{Frozen Qwen3.6}}\\
Global / ReLU--Sum & Contiguous & 2.15 & 97.66 & 99.12 & 9.38 & 88.48 & 94.14 & 28.71 & 58.59 & 74.12 \\
\arrayrulecolor{black!38}\midrule[.32pt]\arrayrulecolor{black}
\multirow{2}{*}{GQA / ReLU--Sum} & Contiguous & 3.12 & 96.88 & 99.02 & 7.62 & 91.41 & 97.07 & 28.71 & 61.72 & 81.25 \\
 & \spark{} & \textcolor{teal}{\textbf{0.39}} & \textbf{99.41} & 99.66 & \textcolor{teal}{\textbf{0.98}} & \textbf{96.68} & 97.17 & \textcolor{teal}{\textbf{0.78}} & \textbf{88.09} & 88.62 \\
\arrayrulecolor{black!38}\midrule[.32pt]\arrayrulecolor{black}
\multirow{2}{*}{GQA / Sum} & Contiguous & 2.93 & 96.88 & 98.88 & 9.96 & 88.67 & 95.46 & 24.61 & 62.30 & 79.39 \\
 & \spark{} & \textcolor{teal}{\textbf{0.20}} & \textbf{99.41} & 99.46 & \textcolor{teal}{\textbf{1.76}} & \textbf{96.68} & 97.17 & \textcolor{teal}{\textbf{1.56}} & \textbf{86.52} & 87.40 \\
}
\newcommand{\configurationnote}{For frozen Qwen3.6, each configuration specifies the selection sharing and score aggregation rules.}
\newcommand{\metricheads}{\textcolor{teal}{\textbf{Gap}\,$\downarrow$} & Worst\,$\uparrow$ & Mean\,$\uparrow$}
\newcommand{\offsetheader}[4]{%
#1 & \multicolumn{3}{c}{\textbf{#2 tokens}} &
\multicolumn{3}{c}{\textbf{#3 tokens}} & \multicolumn{3}{c}{\textbf{#4 tokens}}\\
\cmidrule(lr){3-5}\cmidrule(lr){6-8}\cmidrule(l){9-11}
\textbf{Configuration} & \textbf{Grouping} & \metricheads & \metricheads & \metricheads\\
\midrule
}
\newcommand{\accuracygrid}[2]{%
\small
\setlength{\tabcolsep}{3pt}
\renewcommand{\arraystretch}{1.02}
\begin{tabular*}{\textwidth}{@{\extracolsep{\fill}}ll*{3}{>{\columncolor{mint!55}}rrr}@{}}
\toprule
#1
\bottomrule
\end{tabular*}
\par\smallskip
\begin{minipage}{\textwidth}\footnotesize
Gap is the range of unrounded phase accuracies (pp). Worst and Mean are accuracies (\%).
#2
\end{minipage}%
}
\newcommand{\offsettable}[4]{%
\accuracygrid{\offsetheader{&}{#1}{#2}{#3}#4}%
{\configurationnote{} Bold marks the lower Gap and higher Worst in each GQA pair.}%
}
\begin{table*}[t]
\centering
\caption{\textbf{NIAH with four-token records.}
At 128K with GQA-shared selection and ReLU--Sum, \spark{} narrows the phase gap from 20.70 to 1.56 pp and raises worst-phase accuracy from 75.00\% to 87.70\%.}
\label{tab:main}
\offsettable{32K}{64K}{128K}{\accuracyFour}
\end{table*}
\begin{figure*}[t]
\centering
\begin{minipage}[t]{\columnwidth}
\centering
\captionsetup{type=figure}
\includegraphics[width=\linewidth]{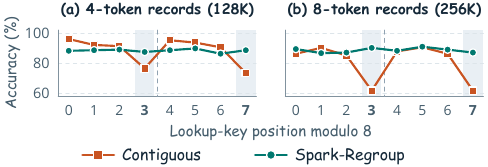}
\caption{\textbf{Accuracy with four- and eight-token records.} Each prompt contains 16,000 records. Qwen3.6 uses GQA-shared selection and ReLU--Sum. Each point reports accuracy over 256 prompts.}
\label{fig:niah-positions}
\end{minipage}\hfill
\begin{minipage}[t]{\columnwidth}
\centering
\captionsetup{type=figure}
\includegraphics[width=\linewidth]{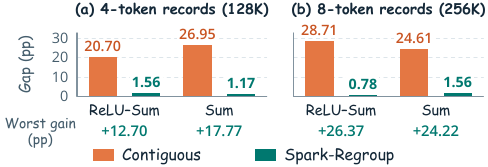}
\caption{\textbf{Phase gaps with four- and eight-token records.} We evaluate Qwen3.6 with GQA-shared selection on prompts containing 16,000 records. Worst~gain measures the increase in worst-phase accuracy over contiguous chunking in percentage points.}
\label{fig:niah-gaps}
\end{minipage}
\end{figure*}

How pronounced are periodic weak spots when sparse attention indexers compress adjacent keys?
Can grouping keys by query-aware similarity mitigate them?
To answer these questions, we first quantify periodic weak spots in Qwen4, which employs a compressed indexer, using Qwen3.6 as a closely matched dense-attention reference.
We then introduce a parameter-free compressed indexer into frozen Qwen3.6 and compare contiguous chunking with \spark{} under the same group size and compression operator.

Our needle-in-a-haystack (NIAH) evaluation uses two record formats.
With four-token records, the lookup key and target value can share a chunk at certain phases, providing a potential retrieval shortcut that may mask the impact of periodic weak spots on overall accuracy.
To mitigate this shortcut, we increase the key--value offset from two to four tokens in the eight-token format.

\subsection{Experimental Setup}
\label{sec:protocol}

\paragraph{Models and controls.}
Qwen3.6-35B-A3B and Qwen4-35B-A3B \citep{qwen36,qwen4} share closely matched model architectures, with identical depth, hidden dimension, and mixture-of-experts configurations.
Both comprise ten four-layer blocks, each consisting of three Gated DeltaNet layers followed by an attention layer with 16 query heads and two KV heads.
The key architectural distinction for our study lies in these ten attention layers.
Qwen3.6 employs dense gated attention, whereas Qwen4 employs QSA with a compressed indexer.

To compare grouping strategies within the same model, we introduce a parameter-free MoBA-style indexer \citep{moba} into only the ten dense attention layers of frozen Qwen3.6 (Section~\ref{sec:interface}).
Both Qwen4's native indexer and ours compress $m=4$ keys into a single index key using average pooling.
Contiguous chunking and \spark{} each select at most $K=512$ historical entries per KV head.
With four keys per entry, this limits each head to 2,048 historical tokens.
Local attention also covers the unfinished chunk for contiguous chunking or the causal portion of a 256-token block for \spark{}.

\begin{table*}[t]
\centering
\caption{\textbf{NIAH with eight-token records.}
At 256K with GQA-shared selection and ReLU--Sum, \spark{} narrows the phase gap from 28.71 to 0.78 pp and raises worst-phase accuracy from 61.72\% to 88.09\%.}
\label{tab:separated}
\offsettable{64K}{128K}{256K}{\accuracyEight}
\end{table*}
\paragraph{NIAH evaluation.}
Following the phase-controlled NIAH evaluations of \citet{pws} and \citet{msa2}, we embed a lookup table in English text\footnote{We use the training split of \href{https://huggingface.co/datasets/agentlans/high-quality-english-sentences/tree/5dfcb23b31fa9b85ce90b5713fcbba29179f2401}{\emph{High-Quality English Sentences}}, available under the \href{https://opendatacommons.org/licenses/by/1-0/}{ODC Attribution License}.} and ask the model to return the target value for a given lookup key \citep{ruler}.
The lookup key and target value each occupy a single token.
Each record encodes one key--value pair in either four or eight tokens.
The key--value offset is the position of the value minus that of the lookup key.

\smallskip
\noindent
\begin{minipage}{\columnwidth}
The example below shows the five parts of a prompt and the same key--value pair in both record formats.\par
\smallskip
\small
\renewcommand{\arraystretch}{1.12}
\begin{tabular*}{\linewidth}{@{\extracolsep{\fill}}ll@{}}
\toprule
\textbf{Instruction} & Answer only with the matching value.\\
\textbf{Prefix} & English text ($a+s$ tokens)\\
\textbf{Lookup table} & A sequence of key--value records\\
\textbf{Suffix} & English text ($b-s$ tokens)\\
\textbf{Question} & What is the value for key \texttt{LoginPage}?\\
\midrule
\emph{Expected answer} & \texttt{Mutual}\\
\midrule
\end{tabular*}\par
\setlength{\tabcolsep}{2pt}
\begin{tabular*}{\linewidth}{@{\extracolsep{\fill}}clc@{}}
\textbf{Tokens} & \textbf{Example record} & \textbf{Offset}\\
\midrule
4 & \texttt{LoginPage} : \texttt{Mutual} . & 2\\
8 & For key \texttt{LoginPage} the value is \texttt{Mutual} . & 4\\
\bottomrule
\end{tabular*}
\end{minipage}
\par\smallskip
At $s=0$, the table starts about a quarter of the way through the prompt, with $a$ tokens in the prefix and $b$ in the suffix.
Varying $s$ from 0 to 7 shifts the entire table one token at a time while keeping the records, question, and total prompt length fixed.
We define phase as the lookup key's zero-based position in the formatted prompt modulo four, before regrouping.
The eight shifts cover each phase twice (\mbox{Figure~\ref{fig:niah-positions}}).
For each record format and context length, we evaluate 256 targets, each at all eight shifts.
We quantify the severity of periodic weak spots using the \emph{phase gap}, the difference in percentage points (pp) between the highest and lowest phase accuracies.
We also report worst-phase and mean accuracy.

For inference, we use vLLM \citep{vllm} with BF16 and 16,384-token prefill segments.
All Qwen3.6 variants receive identical formatted inputs. With thinking disabled, we decode greedily for up to eight tokens and score the first word by exact match.
Prompt lengths exclude the chat template, and 1K denotes 1,000 tokens.

\subsection{NIAH with Four-Token Records}
\label{sec:results}
Following \citet[Figure~26]{msa2}, we place the target value two tokens after the lookup key.
Tables of 4,000, 8,000, and 16,000 records occupy half of the 32K, 64K, and 128K prompts, respectively.

At 128K, the phase gap is 0.98 pp for dense Qwen3.6 and 31.64 pp for native Qwen4 (Table~\ref{tab:main}).
On frozen Qwen3.6, contiguous chunking with ReLU--Sum yields a phase gap of 36.13~pp with Global-shared selection and 20.70~pp with GQA-shared selection.
All three sparse variants perform worst at phase 3.
Accuracy at this phase is 60.55\% for native Qwen4, 58.98\% for Qwen3.6 with Global-shared selection, and 75.00\% for Qwen3.6 with GQA-shared selection.
These results suggest that periodic weak spots can arise even without indexer training.

\spark{} mitigates these periodic weak spots on frozen Qwen3.6.
At 128K with GQA-shared selection and ReLU--Sum, it raises worst-phase accuracy from 75.00\% to 87.70\% and narrows the phase gap from 20.70 to 1.56 pp (\mbox{Figure~\ref{fig:niah-gaps}a}).
Mean accuracy, however, remains comparable at 88.67\% for contiguous chunking and 88.38\% for \spark{}.

\begin{table}[t]
\centering
\caption{\textbf{A potential retrieval shortcut in contiguous chunking.}
For four- and eight-token records, we report the accuracy of contiguous chunking relative to dense attention over phases 0 and 1 at matched record counts.}
\label{tab:matched}
\small\setlength{\tabcolsep}{3pt}
\renewcommand{\arraystretch}{1.02}
\begin{tabular*}{\columnwidth}{@{\extracolsep{\fill}}rcccc@{}}
\toprule
& \multicolumn{2}{c}{\textbf{4-token records}} & \multicolumn{2}{c@{}}{\textbf{8-token records}}\\
\cmidrule(lr){2-3}\cmidrule(l){4-5}
\textbf{Records} & Context & $\Delta$Acc. (pp) & Context & $\Delta$Acc. (pp)\\
\midrule
4,000 & 32K & $+0.98$ & 64K & $-0.39$ \\
8,000 & 64K & $+0.68$ & 128K & $+0.10$ \\
16,000 & 128K & $+5.18$ & 256K & $-9.57$ \\
\bottomrule
\end{tabular*}
\end{table}

One possible explanation for the similar mean accuracies is a retrieval shortcut in contiguous chunking.
At phases 0 and 1, the lookup key occupies one of the first two positions in a four-token chunk, so the target value falls in the same chunk.
Selecting this chunk therefore gives main attention access to both tokens simultaneously.

To examine whether this unintended shortcut artificially inflates accuracy, we pool results over phases 0 and 1 and define $\Delta\mathrm{Acc.}$ as the accuracy of contiguous chunking minus that of dense attention.
At 128K, contiguous chunking with GQA-shared selection and ReLU--Sum outperforms dense Qwen3.6 by 5.18~pp, providing evidence for this shortcut.

\begin{table*}[t]
\centering
\caption{\textbf{Mean time per request in seconds ($\downarrow$).}
For both four- and eight-token records, we time prefill and up to eight decoding steps on H20 GPUs using the same 128 prompts per column.}
\label{tab:time}
\small\setlength{\tabcolsep}{6.427pt}
\renewcommand{\arraystretch}{1.02}
\begin{tabular*}{\textwidth}{@{}ll@{\extracolsep{\fill}\hspace{2\tabcolsep}}*{6}{w{r}{4.2em}}@{}}
\toprule
& & \multicolumn{3}{c}{\textbf{4-token records}} & \multicolumn{3}{c}{\textbf{8-token records}}\\
\cmidrule(lr){3-5}\cmidrule(l){6-8}
\textbf{Configuration} & \textbf{Grouping} & 32K & 64K & 128K & 64K & 128K & 256K\\
\midrule
Qwen3.6 (dense) & --- & 2.07 & 5.22 & 15.16 & 5.22 & 15.16 & 49.35 \\
Qwen4 (QSA) & Contiguous & 2.08 & 4.08 & 8.20 & 4.07 & 8.16 & 16.82 \\
\midrule
\multicolumn{8}{@{}l}{\textit{Frozen Qwen3.6}}\\
Global / ReLU--Sum & Contiguous & 1.92 & 3.93 & 8.49 & 3.92 & 8.48 & 19.89 \\
\arrayrulecolor{black!38}\midrule[.32pt]\arrayrulecolor{black}
\multirow{2}{*}{GQA / ReLU--Sum} & Contiguous & 1.93 & 3.95 & 8.54 & 3.95 & 8.54 & 20.06 \\
 & \spark{} & 2.10 & 4.32 & 9.35 & 4.31 & 9.35 & 22.07 \\
\arrayrulecolor{black!38}\midrule[.32pt]\arrayrulecolor{black}
\multirow{2}{*}{GQA / Sum} & Contiguous & 1.86 & 3.67 & 7.46 & 3.67 & 7.45 & 15.72 \\
 & \spark{} & 2.03 & 4.05 & 8.25 & 4.04 & 8.24 & 17.58 \\
\bottomrule
\end{tabular*}
\par\smallskip
\begin{minipage}{\textwidth}\footnotesize
\configurationnote
\end{minipage}
\end{table*}
\subsection{NIAH with Eight-Token Records}
\label{sec:separated}
{\widowpenalty=10000 To mitigate the unintended retrieval shortcut in the four-token NIAH format, we use eight-token records with a four-token key--value offset (Section~\ref{sec:protocol}).
This places the lookup~key and target value in separate contiguous chunks at every phase.\par}

We match the two formats by target pair, ordered distractors, and table shift.
The table still fills half the prompt, so doubling the record length doubles the context length at a fixed record count.
We recompute phase for each prompt because the two extra tokens before each key shift its phase by two modulo four.

Table~\ref{tab:matched} shows that at 16,000 records, $\Delta\mathrm{Acc.}$ falls from $+5.18$~pp for four-token records at 128K to $-9.57$~pp for eight-token records at 256K. These results are consistent with a benefit from joint access in the four-token format.

With the larger offset, \spark{} improves worst-phase accuracy over contiguous chunking at every context length (Table~\ref{tab:separated}).
The gain grows from 2.54~pp at 64K to 5.27~pp at 128K and 26.37~pp at 256K.
The corresponding mean gains are 0.63, 0.10, and 7.37 pp.
At 256K, the phase gap falls from 28.71 to 0.78 pp (\mbox{Figure~\ref{fig:niah-gaps}b}).

Across all six settings, \spark{} consistently narrows the phase gap and improves worst-phase accuracy over contiguous chunking.

\subsection{Indexer Ablations}
\label{sec:ablate}
\paragraph{Sparse selection sharing.}
With contiguous groups of four, giving each KV head its own sparse selection improves mean accuracy in five of six settings.
At 16,000 records, switching from Global-shared to GQA-shared raises accuracy from 82.03\% to 88.67\% with four-token records and from 74.12\% to 81.25\% with eight-token records.
Independent selection per KV head accommodates different attention preferences across query groups while keeping the per-head budget fixed.

\paragraph{Index score aggregation.}
Sum aggregation, implemented by averaging query heads, reduces the index dot-product cost per query position and candidate group from $16\times256$ to $2\times256$ scalar multiply--accumulates.
This matches the $4\times128$ dot-product cost of Qwen4's native indexer \citep{qwen4}.

At 256K with eight-token records, Sum aggregation lowers contiguous accuracy by 1.86 pp and \spark{} accuracy by 1.22 pp.
Regrouping still gains 8.01~pp.
The reductions in phase gap and gains in worst-phase accuracy persist under both ReLU--Sum and Sum aggregation.

\subsection{Inference Time}
\label{sec:time}
We measure prefill and decoding together after warm-up, with prefix caching disabled.
We synchronize CUDA before and after generation.

With GQA-shared selection and ReLU--Sum aggregation, request time is about 9\% higher with \spark{} than with contiguous chunking (Table~\ref{tab:time}). At 32K with four-token records, \spark{} takes 2.10\,s versus 2.07\,s for dense Qwen3.6.
At 256K with eight-token records, the corresponding times are 22.07\,s and 49.35\,s.
With Sum aggregation at 256K, \spark{} achieves 87.40\% accuracy in 17.58\,s, compared with 81.25\% in 20.06\,s for contiguous chunking with ReLU--Sum.
Across all three settings at 128K and 256K, \spark{} with Sum aggregation reduces both mean request time and the phase gap relative to contiguous chunking with ReLU--Sum.
\section{Conclusion}
\label{sec:conclusion}
Contiguous chunking can give rise to periodic weak spots in compressed sparse attention indexers, even under average pooling.
We derive two-sided bounds on signal dilution in terms of within-group logit variance.
Guided by this analysis, we introduce \spark{}, which shifts the grouping criterion \textbf{from positional adjacency to similarity} in attention-logit vectors across queries, while preserving the group size and compression operator.
On frozen Qwen3.6-35B-A3B, \spark{} improves worst-phase accuracy over contiguous chunking across all six NIAH settings.
At 256K with eight-token records, it narrows the phase gap from 28.71 to 0.78 percentage points and raises mean accuracy from 81.25\% to 88.62\%.
More broadly, our findings suggest that similarity in attention logits across queries can complement positional adjacency as a criterion for grouping keys for compression.

\onecolumn
\appendix
\section{Theoretical Analysis}
\label{app:theory}

\begin{proof}[Proof of Proposition~\ref{prop:dilution}]
Let $a_i=z_t-z_i\geq0$ for each $i\in G$.
Since $a_t=0$, at most $m-1$ terms are nonzero.
By Eqs.~\eqref{eq:logit-drop} and~\eqref{eq:dispersion},
\[
 \sum_{i\in G}a_i=m\Delta_{\query}(G),
 \qquad
 \sum_{i\in G}a_i^2=m\left(V_{\query}(G)+\Delta_{\query}(G)^2\right).
\]
Nonnegativity and the Cauchy--Schwarz inequality over the $m-1$ terms with $i\ne t$ give
\[
 \sum_{i\in G}a_i^2
 \leq\left(\sum_{i\in G}a_i\right)^2
 \leq(m-1)\sum_{i\in G}a_i^2.
\]
Substituting the preceding identities and rearranging yields
\[
 \frac{V_{\query}(G)}{m-1}
 \leq\Delta_{\query}(G)^2
 \leq(m-1)V_{\query}(G).
\]
Taking square roots gives Eq.~\eqref{eq:dilution}.

For nonconstant logits, the lower bound is attained if and only if a single logit lies below $m-1$ equal maxima, while the upper bound is attained if and only if a single logit lies above $m-1$ equal minima.
Both bounds are attained when all logits are equal.
\end{proof}

\subsection{Signal Dilution under Token-Wise Weighted Pooling}
\label{app:weighted-dilution}

We extend the upper bound in Proposition~\ref{prop:dilution} to normalized token-wise weighted pooling.
For a group $G$ of $m$ keys, let $\widetilde{\key}_G=\sum_{i\in G}w_i\key_i$, where $w_i\geq0$ and $\sum_{i\in G}w_i=1$.
The token-wise weights are shared across all key channels.
For a query $\query$, define $z_i=\query^\top\key_i$, $t\in\arg\max_{i\in G}z_i$, and $\Delta_{\query,w}(G)=z_t-\query^\top\widetilde{\key}_G$.

\begin{proposition}[Signal Dilution under Normalized Token-Wise Weighted Pooling]
\label{prop:weighted-dilution}
For any group $G$ of $m$ keys and normalized token-wise weights $\{w_i\}_{i\in G}$,
\[
0\leq\Delta_{\query,w}(G)
\leq\sqrt{m\left(1-2w_t+\|w\|_2^2\right)V_{\query}(G)}.
\]
\end{proposition}

\begin{proof}
Nonnegativity follows from convexity.
Let $c=e_t-w$, where $e_t$ is the standard basis vector at $t$ and $\sum_{i\in G}c_i=0$.
\[
\Delta_{\query,w}(G)
=\sum_{i\in G}c_i z_i
=\sum_{i\in G}c_i(z_i-\bar z_G).
\]
Applying the Cauchy--Schwarz inequality gives
\[
|\Delta_{\query,w}(G)|
\leq\|c\|_2\sqrt{mV_{\query}(G)},
\]
where $\|c\|_2^2=1-2w_t+\sum_{i\in G}w_i^2=1-2w_t+\|w\|_2^2$.
\end{proof}

Setting $w_i=1/m$ gives $m(1-2/m+1/m)=m-1$, recovering the upper bound in Proposition~\ref{prop:dilution}.
The lower bound in Eq.~\eqref{eq:dilution} need not hold for arbitrary normalized weights.
For example, $w_t=1$ gives $\Delta_{\query,w}(G)=0$ even when $V_{\query}(G)>0$.
The upper bound applies to normalized token-wise weighted pooling, including MSA2's per-head Softmax Pool logits.

\subsection{Signal Dilution under Channel-Wise Weighted Pooling}
\label{app:channel-dilution}

In GLM-5.3-Flash \citep{glm53flash}, \href{https://github.com/huggingface/transformers/blob/v5.20.0/src/transformers/models/glm5_next/modeling_glm5_next.py\#L893-L906}{IndexPool} normalizes its weights over the four positions of each complete group by applying softmax separately in each key channel.
We analyze the scaled dot product for a single indexer head before ReLU and aggregation across heads.
For a group $G$ of $m$ keys, let $\mathbf W=(w_{ic})_{i\in G,\,1\leq c\leq d}$ have nonnegative columns $w^{(c)}$ that each sum to one.
Writing $u_{ic}=q_c k_{ic}$ for channel $c$'s contribution to $z_i$, we have
\[
 (\widetilde{\key}_G)_c=\sum_{i\in G}w_{ic}k_{ic},\qquad
 z_i=\sum_{c=1}^d u_{ic},\qquad
 \widetilde z_G=\query^\top\widetilde{\key}_G
 =\sum_{c=1}^d\sum_{i\in G}w_{ic}u_{ic}.
\]

\paragraph{Why logit variance alone is insufficient.}
The lower bound in Eq.~\eqref{eq:dilution} can already fail when all channels share the same nonuniform weights (Appendix~\ref{app:weighted-dilution}).
With distinct weights across channels, even the upper bound can fail because $\widetilde z_G$ may lie outside the range of the individual logits.
For any $a>0$, let $\query=(a,a)^\top$, $\key_1=\key_2=(1,-1)^\top$, and $\key_3=\key_4=(-1,1)^\top$.
The two channels cancel in every individual logit, yet $w^{(1)}=(1,1,3,3)^\top/8$ and $w^{(2)}=(3,3,1,1)^\top/8$ give $\widetilde z_G=-a$.
Swapping the columns gives $\widetilde z_G=a$.
Thus the signed drop $\Delta_{\query,\mathbf W}(G)=z_t-\widetilde z_G$, with $t\in\arg\max_{i\in G}z_i$, can equal $\pm a$ even when $V_{\query}(G)=0$.

\begin{proposition}[Signal Dilution under Channel-Wise Weighted Pooling]
\label{prop:channel-dilution}
Let $V_{\query,c}(G)=m^{-1}\sum_{i\in G}(u_{ic}-\bar u_c)^2$, where $\bar u_c=m^{-1}\sum_{i\in G}u_{ic}$.
For any nonnegative reference weights $w$ summing to one,
\[
 |\Delta_{\query,\mathbf W}(G)|
 \leq \sqrt m\left(
 \|e_t-w\|_2\sqrt{V_{\query}(G)}
 +\sum_{c=1}^d\|w^{(c)}-w\|_2\sqrt{V_{\query,c}(G)}
 \right).
\]
\end{proposition}
\begin{proof}
Add and subtract the token-wise weighted logit $\sum_{i\in G}w_i z_i$.
Since $\sum_{i\in G}(w_i-w_{ic})=0$ for each channel,
\[
 \Delta_{\query,\mathbf W}(G)
 =\Delta_{\query,w}(G)
 +\sum_{c=1}^d\sum_{i\in G}(w_i-w_{ic})(u_{ic}-\bar u_c).
\]
Apply Proposition~\ref{prop:weighted-dilution} to the first term and Cauchy--Schwarz to each inner sum, then use the triangle inequality.
\end{proof}

When all channels share weights $w$, the second term vanishes and we recover Proposition~\ref{prop:weighted-dilution}.

\paragraph{A mixed-norm bound.}
To measure channel-wise logit dispersion, let $\bar{\key}_G=m^{-1}\sum_{i\in G}\key_i$ and collect the centered logit contributions in a matrix $\mathbf X\in\mathbb R^{d\times m}$ with entries
\[
 X_{ci}=u_{ic}-\bar u_c=q_c(k_{ic}-\bar k_{G,c}),\qquad c=1,\ldots,d,\quad i\in G.
\]
We define the mixed $\ell_{2,1}$ norm as the sum of the Euclidean norms of the rows,
\[
 \|\mathbf X\|_{2,1}
 =\sum_{c=1}^d\left(\sum_{i\in G}X_{ci}^2\right)^{1/2}
 =\sqrt m\sum_{c=1}^d\sqrt{V_{\query,c}(G)}.
\]
Choosing $w=e_t$ in Proposition~\ref{prop:channel-dilution} eliminates the first term.
Since $\|e_t-w^{(c)}\|_2^2=1-2w_{tc}+\|w^{(c)}\|_2^2\leq 2$ for every channel, we obtain
\[
 \boxed{|\Delta_{\query,\mathbf W}(G)|\leq\sqrt{2}\,\|\mathbf X\|_{2,1}.}
\]
Applying Cauchy--Schwarz across channels gives a further bound in terms of the total within-group variance of the keys,
\[
 |\Delta_{\query,\mathbf W}(G)|\leq\sqrt{2}\,\|\mathbf X\|_{2,1}
 \leq\sqrt{2m}\,\|\query\|_2
 \sqrt{\frac1m\sum_{i\in G}\|\key_i-\bar{\key}_G\|_2^2}.
\]
Both upper bounds on the absolute logit drop hold uniformly over all normalized channel weights.

\subsection{From Signal Dilution to a Pairwise Objective}
\label{app:pairwise-objective}

For each query $\query_s$, write $z_{si}=\query_s^\top\key_i$ and $\bar z_{sG}=m^{-1}\sum_{i\in G}z_{si}$.
Squaring both bounds in Eq.~\eqref{eq:dilution} and averaging over the $S$ queries gives
\[
 \frac{V_{\mathbf Q}(G)}{m-1}
 \leq\frac{1}{S}\sum_{s=1}^S\Delta_{\query_s}(G)^2
 \leq(m-1)V_{\mathbf Q}(G),
 \qquad V_{\mathbf Q}(G)=\frac{1}{S}\sum_{s=1}^SV_{\query_s}(G).
\]
For fixed $m$, summing over $G\in\mathcal P$ makes both bounds proportional to the objective in Eq.~\eqref{eq:objective}.
For one query, expanding the pairwise squared differences yields the variance identity
\[
 \sum_{i,j\in G}(z_{si}-z_{sj})^2
 =2m\sum_{i\in G}z_{si}^2-2\left(\sum_{i\in G}z_{si}\right)^2
 =2m^2V_{\query_s}(G).
\]
Averaging over queries yields Eq.~\eqref{eq:distortion} via the query-aware distance in Eq.~\eqref{eq:dissimilarity},
\[
 \frac{1}{S}\sum_{s=1}^S(z_{si}-z_{sj})^2
 =\frac{1}{S}\|\mathbf Q(\key_i-\key_j)\|_2^2
 =(\key_i-\key_j)^\top\mathbf M(\key_i-\key_j).
\]

Finally, let $\mathbf M=\mathbf A\mathbf A^\top$ and $\mathbf x_i=\mathbf A^\top\key_i$.
Inner products are preserved up to the same scaling:
\[
 \mathbf x_i^\top\mathbf x_j
 =\key_i^\top\mathbf A\mathbf A^\top\key_j
 =\frac{1}{S}(\mathbf Q\key_i)^\top(\mathbf Q\key_j)
 =\frac{1}{S}\mathbf z_i^\top\mathbf z_j.
\]
Thus cosine similarity between nonzero transformed features equals cosine similarity between their attention-logit vectors.
This identity does not imply that cosine-based splits minimize the squared-distance objective.

\subsection{Complexity of Recursive Grouping}
\label{app:regrouping-cost}

We now prove Proposition~\ref{prop:regrouping}.
\begin{proof}
For simplicity, let $N=B2^L$, where $L$ is the depth of the temporal tree and $B/m$ is a power of two greater than one.

Let $C(n)$ denote the cost of grouping $n$ keys within an $n\times n$ rectangle.
For each KV head, we compute and factor the query second moment and transform the keys once per rectangle.
With fixed model dimensions, this preprocessing takes $O(n)$ time.
We then recursively bisect the transformed keys until each group contains $m$ keys.
At depth $r$, each of the $2^r$ nodes partitions $n/2^r$ keys in linear time.
For $n\geq B$, the total cost of preprocessing and all $\log_2(n/m)$ bisection levels is
\begin{equation}
\label{eq:feature-cost}
\begin{aligned}
 C(n)&=O(n)+\sum_{r=0}^{\log_2(n/m)-1}
 2^r O\!\left(\frac{n}{2^r}\right)\\
 &=O\!\left(n\log_2\frac{n}{m}\right).
\end{aligned}
\end{equation}
Let $T(n)$ denote the total regrouping cost for a temporal interval of length $n$.
By this temporal decomposition, each bisection produces two recursive subproblems of size $n/2$ and one rectangle containing $n/2$ keys.
Since all queries within the rectangle share a single partition,
\begin{equation}
\label{eq:temporal-cost}
 T(n)=2T(n/2)+C(n/2),\quad T(B)=0.
\end{equation}
At temporal depth $\ell$, there are $2^\ell$ rectangles, each containing $N/2^{\ell+1}$ keys.
Summing over all $L=\log_2(N/B)$ levels gives
\begin{equation}
\label{eq:total-cost}
\begin{aligned}
 T(N)
 &=\sum_{\ell=0}^{L-1}
 2^\ell C\!\left(\frac{N}{2^{\ell+1}}\right)\\
 &=O\!\left(
 \frac{N}{2}\sum_{\ell=0}^{L-1}
 \log_2\frac{N}{2^{\ell+1}m}
 \right)\\
 &=O\!\Biggl(
 N\underbrace{\;\log_2\frac{N}{m}\;}_{\text{Feature-space bisection}}
 \quad\underbrace{\;\log_2\frac{N}{B}\;}_{\text{Temporal bisection}}
 \Biggr)\\
 &=O(N\log^2 N).
\end{aligned}
\end{equation}
For arbitrary sequence lengths, clipping the temporal tree to the available positions preserves the same asymptotic bound.
\end{proof}

\subsection{Complexity of Chunked Prefilling}
\label{app:seg-cost}
For $R=N/P$ full segments, each pair of segments contributes one additional rectangle, giving a total regrouping cost of
\begin{equation}
\label{eq:seg-cost}
\begin{aligned}
 T_{\mathrm{seg}}(N)
 &=R\,T(P)+\binom{R}{2}C(P)\\
 &=O\!\left(N\log^2 P+\frac{N^2}{P}\log P\right).
\end{aligned}
\end{equation}
For a partial final segment, we clip query intervals to the available rows.

\section{Implementation Details}

We use diagonal blocks of $B=256$ tokens for temporal bisection.

\subsection{Landmark-Based Balanced Bisection}
\label{app:landmarks}
In practice, we sample up to 32 landmarks at the midpoints of equal-sized intervals in the current key order.
At each node, we initialize the centers with the pair of landmarks of lowest cosine similarity. We then split the landmarks at the median score and update each center to its subset mean, repeating this step twice in total.
We organize the resulting centers into a landmark tree of up to four levels.
To exploit GPU parallelism, we compute split scores at all nodes in this tree using a single batched GEMM and then apply rank cutoffs level by level.
Landmarks are resampled within each child for the next four-level block.

\subsection{Query Second-Moment Estimation}
\label{app:moment}
Let $w$ denote the nominal width of the rectangle $\mathcal Q\times\mathcal K$.
For cross-segment rectangles, $w=P$.
We divide $\mathcal Q$ into $\min(|\mathcal Q|,w/4)$ strata of nearly equal size.
We form $\Omega\subseteq\mathcal Q$ by sampling one query position per stratum, favoring underrepresented residues modulo 4, 8, and 16 in that order.
For each KV head $g$, we estimate the uncentered query second moment $\widehat{\mathbf M}_g$ and compute its regularized Cholesky factor $\mathbf L_g$ in FP32,
\begin{equation}
\label{eq:moment}
\begin{aligned}
 \widehat{\mathbf M}_g
 &=\frac{1}{|\Omega||\mathcal H_g|}
 \sum_{i\in\Omega}\sum_{h\in\mathcal H_g}
 \query_{i,h}\query_{i,h}^\top,\\
 \mathbf L_g\mathbf L_g^\top
 &=\widehat{\mathbf M}_g+10^{-3}\frac{\operatorname{tr}(\widehat{\mathbf M}_g)}{d}\mathbf I,
\end{aligned}
\end{equation}
where $\mathbf I$ is the $d\times d$ identity matrix.
We cast $\mathbf L_g$ to BF16 and use it as $\mathbf A_g$, the head-specific estimate of $\mathbf A$ in Eq.~\eqref{eq:transform}. A zero moment yields a zero factor.

\section{Matching the Local Attention Budget}
\label{app:local-budget}

To test whether the larger local region explains the mitigation of periodic weak spots, we match the local attention budget of contiguous chunking to that of \spark{}.
Under \emph{Contiguous + Local}, each query attends to all keys from the start of its aligned 256-token block through its own position and selects contiguous four-key chunks from earlier blocks.
With local attention matched, \spark{} narrows the phase gap and improves worst-phase accuracy in all six settings (Table~\ref{tab:local-budget}).
At 256K with eight-token records, expanding the local region reduces the gap from 28.71 to 26.17~pp. Regrouping reduces it further to 0.78~pp.

\begin{table}[!htbp]
\centering
\caption{\textbf{Local attention and periodic weak spots on frozen Qwen3.6.}
For both four- and eight-token records, all variants use GQA-shared selection, ReLU--Sum aggregation, and at most 512 historical entries per KV head. Contiguous uses the unfinished chunk for local attention (Tables~\ref{tab:main} and~\ref{tab:separated}).}
\label{tab:local-budget}
\def\localBudgetFour{%
\multirow{3}{*}{GQA / ReLU--Sum} & Contiguous & 6.25 & 92.97 & 97.61 & 10.35 & 88.48 & 95.70 & 20.70 & 75.00 & 88.67 \\
 & Contiguous + Local & 7.81 & 91.80 & 97.46 & 10.94 & 87.70 & 95.36 & 19.14 & 76.56 & 89.11 \\
 & \spark{} & \textcolor{teal}{\textbf{0.59}} & \textbf{98.24} & 98.54 & \textcolor{teal}{\textbf{0.98}} & \textbf{95.70} & 96.14 & \textcolor{teal}{\textbf{1.56}} & \textbf{87.70} & 88.38 \\
}
\def\localBudgetEight{%
\multirow{3}{*}{GQA / ReLU--Sum} & Contiguous & 3.12 & 96.88 & 99.02 & 7.62 & 91.41 & 97.07 & 28.71 & 61.72 & 81.25 \\
 & Contiguous + Local & 1.76 & 98.24 & 99.56 & 7.03 & 92.38 & 97.36 & 26.17 & 65.82 & 83.25 \\
 & \spark{} & \textcolor{teal}{\textbf{0.39}} & \textbf{99.41} & 99.66 & \textcolor{teal}{\textbf{0.98}} & \textbf{96.68} & 97.17 & \textcolor{teal}{\textbf{0.78}} & \textbf{88.09} & 88.62 \\
}
\accuracygrid{%
\offsetheader{\multicolumn{2}{@{}l}{\textbf{Four-token records}}}{32K}{64K}{128K}
\localBudgetFour
\midrule
\offsetheader{\multicolumn{2}{@{}l}{\textbf{Eight-token records}}}{64K}{128K}{256K}
\localBudgetEight
}{Bold marks the lower Gap and higher Worst between Contiguous + Local and \spark{}.}
\end{table}
\end{document}